\documentclass[11pt]{article}
\usepackage[preprint]{acl}
\usepackage{times}
\usepackage{latexsym}
\usepackage[T1]{fontenc}
\usepackage[utf8]{inputenc}
\usepackage{microtype}
\usepackage{inconsolata}
\usepackage{graphicx}
\usepackage{amsmath,amssymb,amsthm}
\usepackage{booktabs,tabularx,array}
\usepackage{colortbl}
\definecolor{rbnavy}{HTML}{203D55}
\definecolor{rbteal}{HTML}{E7F2F1}
\definecolor{rbstripe}{HTML}{F3F6F8}
\usepackage{placeins}
\usepackage{tikz}
\usetikzlibrary{arrows.meta,positioning,calc}
\newtheorem{theorem}{Theorem}
\newcommand{\rb}{\textsc{VeriLing}}
\newcommand{\ok}{\mathsf{ok}}
\newcommand{\viol}{\mathsf{violation}}
\newcommand{\unk}{\mathsf{unknown}}
\newcommand{\Cl}{\operatorname{Cl}}

\newcommand{\code}[1]{\texttt{#1}}

\title{VeriLing: A Linguistic Measurement Framework\\with a Formally Verified Core}
\newcommand{\PaperAuthorNames}{Yanjie Zhang}
\newcommand{\PaperAffiliation}{The Hong Kong University of Science and Technology}
\newcommand{\PaperAuthorEmails}{yzhangvj@connect.ust.hk}
\author{\PaperAuthorNames \\
  \PaperAffiliation \\
  \texttt{\PaperAuthorEmails}}

\hypersetup{pdftitle={VeriLing: A Linguistic Measurement Framework with a Formally Verified Core},pdfauthor={\PaperAuthorNames}}
\begin{document}
\maketitle
\begin{abstract}
Understanding the details of an extended AI answer involves predicting word combinations, integrating syntactic dependencies, and recovering compressed relations and meanings. Linguistic research identifies concrete phenomena associated with these processing demands. Measuring them requires decisions about input representations, construction boundaries, semantic classifications, and counting units. We introduce \rb{}, a linguistic measurement framework with a formally verified core. The framework gives executable specifications for six construction families: rare combinations, long dependencies, object relative clauses, stacked nouns, denominal verbs, and inanimate subjects with animate verbs. Python supplies parsed and classified facts; Lean executes selection, measurement, and scoring rules, with machine-checked guarantees for structural validity, count and distance bounds, and scoring invariants. An additional event semantics supports verified derivations of contextual evidence at lexical uses. We instantiate the framework on 419 conversations from seven agent endpoints across medicine, coding, and telecommunications, totaling 837,994 measured words. Controlled specification tests and exact replay check executable behavior, while the resulting profiles reveal distinct domain concentrations of the six phenomena. \rb{} connects linguistic operational definitions to explicit computations, proved properties, and reproducible conversational measurements.
\end{abstract}
\noindent\textbf{Version Note.} This manuscript presents the initial release of VeriLing, focusing on executable linguistic measurements and their formally verified computational properties. Future versions may extend the framework with additional empirical validation and downstream applications.

\section{Introduction}
\begin{figure*}[t]
\centering
\begin{tikzpicture}[x=1cm,y=1cm,font=\small,inner sep=2pt,>=Latex]
\fill[rbnavy,rounded corners=3pt] (0,.2) rectangle (15.6,.94);
\node[anchor=west,text=white,font=\bfseries] at (.28,.57) {Close reading inside an extended AI answer};
\node[anchor=east,text=white,font=\footnotesize] at (15.32,.57) {Words, relations, and interpretations};
\foreach \x/\y in {0/0,5.3/0,10.6/0,0/-2.5,5.3/-2.5,10.6/-2.5} {
 \fill[rbstripe,rounded corners=3pt] (\x,\y) rectangle +(5,-2.3);
}
\node[anchor=north west,font=\small\bfseries,text=rbnavy] at (.2,-.15) {Rare combinations};
\node[anchor=north west,align=left,text width=4.55cm] at (.2,-.58) {``a \textbf{friction dividend}''};
\node[anchor=south west,font=\footnotesize,text=black!70,text width=4.5cm] at (.2,-2.12) {Predict an unusual combination};
\node[anchor=north west,font=\small\bfseries,text=rbnavy] at (5.5,-.15) {Long dependencies};
\node[anchor=north west,align=left,text width=4.55cm] at (5.5,-.58) {``The \textbf{setting}, after several checks,\\\textbf{remains} active.''};
\node[anchor=south west,font=\footnotesize,text=black!70,text width=4.5cm] at (5.5,-2.12) {Integrate across intervening words};
\node[anchor=north west,font=\small\bfseries,text=rbnavy] at (10.8,-.15) {Object relatives};
\node[anchor=north west,align=left,text width=4.55cm] at (10.8,-.58) {``The setting \textbf{the technician}\\\textbf{changed} remains active.''};
\node[anchor=south west,font=\footnotesize,text=black!70,text width=4.5cm] at (10.8,-2.12) {Recover the clause boundary};
\node[anchor=north west,font=\small\bfseries,text=rbnavy] at (.2,-2.65) {Stacked nouns};
\node[anchor=north west,align=left,text width=4.55cm] at (.2,-3.08) {``\textbf{server access policy update}''};
\node[anchor=south west,font=\footnotesize,text=black!70,text width=4.5cm] at (.2,-4.62) {Recover modifier relations};
\node[anchor=north west,font=\small\bfseries,text=rbnavy] at (5.5,-2.65) {Denominal verbs};
\node[anchor=north west,align=left,text width=4.55cm] at (5.5,-3.08) {``You can \textbf{spreadsheet} the results.''};
\node[anchor=south west,font=\footnotesize,text=black!70,text width=4.5cm] at (5.5,-4.62) {Reinterpret a noun as a verb};
\node[anchor=north west,font=\small\bfseries,text=rbnavy] at (10.8,-2.65) {Inanimate subjects};
\node[anchor=north west,align=left,text width=4.55cm] at (10.8,-3.08) {``The \textbf{dashboard insists}\\on a restart.''};
\node[anchor=south west,font=\footnotesize,text=black!70,text width=4.5cm] at (10.8,-4.62) {Recover the intended figurative sense};
\end{tikzpicture}
\caption{Six sources of local processing demands during close reading, following the linguistic account of \citet{clark2026language}. The examples illustrate prediction, integration, relation recovery, and reanalysis. These illustrative constructions motivate the framework's executable measurement specifications. A three-domain conversational benchmark instantiates the definitions and policies in Section~\ref{sec:formal}.}
\label{fig:teaser}
\end{figure*}
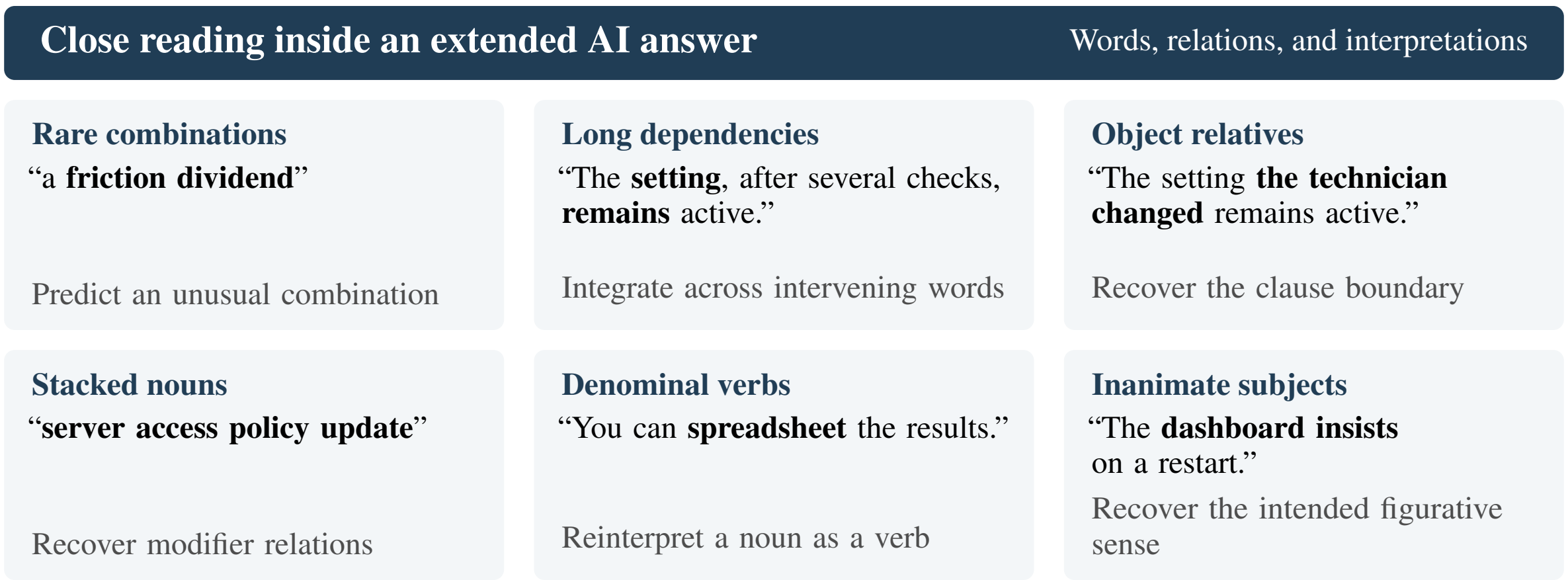

An AI assistant can produce a long explanation, a sequence of troubleshooting instructions, or several rounds of technical advice. Understanding its details requires the reader to connect distant words, recover relations between consecutive nouns, recognize clause boundaries, and interpret words used in unfamiliar grammatical or semantic roles. Each sentence presents local decisions about how its words fit together. These decisions motivate studying the linguistic demands of close reading in AI conversations.

\citet{clark2026language} identify six relevant phenomena in AI-generated language: rare word combinations, long syntactic dependencies, object relative clauses, stacked nouns, denominal verbs, and inanimate subjects with animate verbs. Their account connects the phenomena to predictability, memory, structural analysis, and reanalysis, and examines generated text and meaning-preserving paraphrases. This account supplies the linguistic starting point for our work. Figure~\ref{fig:teaser} illustrates the six families and the local reading operations they involve.

Turning this account into a measurement framework requires specifying how each phenomenon becomes a computational object. For ``server access policy update,'' a noun-stack measure needs a rule for the chain's boundaries, grammatical tags, and minimum length. An object-relative measure must distinguish subject from object extraction and record the presence of a relativizer. A dependency measure needs a position system, an arc definition, and a sentence-length policy. These choices determine the meaning of the resulting counts and comparisons.

Our central question is: \emph{How can linguistic phenomena associated with reading difficulty be specified as executable measurements whose core computations carry machine-checked guarantees?} We approach this question through a measurement specification that identifies the input representation, decision rule, output unit, and properties established for the computation. This makes the path from linguistic concept to reported value explicit.

Existing readability work supplies document-level features and models \citep{pitler2008readability,martinc2021neural}, graded lexical-complexity annotations \citep{shardlow2020complex,shardlow2021semeval}, and reader-specific predictions \citep{gooding2022personalised}. Conversational benchmarks supply interactive tasks with private information, tools, and evolving trajectories \citep{yao2024taubench,lu2025toolsandbox,vijayvargiya2026ambigswe}. Behavioral testing provides controlled inputs and explicit expectations \citep{ribeiro2020checklist,gardner2020contrast,ribeiro2022adatest}. We connect these resources through executable linguistic measurements with formal properties attached to their core computations.

We introduce \rb{}, a linguistic measurement framework with a formally verified core. Python prepares the text and supplies syntactic and probabilistic judgments. Lean~4 \citep{demoura2021lean} executes candidate-selection rules, structural measurements, threshold policies, and scoring. The proofs establish properties such as the noun-tag and length validity of counted stacks, disjoint relative-clause counts, bounded dependency distances, and count invariants. Each measurement retains its representation and unit, so its aggregate value has an inspectable operational meaning.

The framework additionally annotates lexical uses with contextual evidence. Known concepts and completed explanations supply rules for deriving an expression's intended sense or relation. Lean proves closure correctness, verdict soundness, and temporal properties of this derivation process. This module complements the construction measurements with an explicit account of what evidence is available when an expression is used.

We instantiate the framework as a conversational benchmark in medicine, coding, and telecommunications. The corpus contains 419 conversations from seven agent endpoints and 837,994 measured words. Controlled tests examine the specified context and structural rules, and exact replay reconstructs the saved scoring outputs. The six-family profiles reveal different domain concentrations: coding has the highest rare-combination density, while telecommunications has the highest noun-stack density. The benchmark demonstrates how a shared measurement framework supports interpretable comparisons across interaction settings.

Our contributions are:
\begin{itemize}
\item Executable linguistic measurement specifications for six construction families, with explicit input representations, decision policies, and counting units.
\item A Python--Lean framework whose core computations have machine-checked structural, measurement, scoring, and contextual-derivation properties.
\item A three-domain benchmark instantiation with controlled specification tests, exact replay, and per-family profiles across seven agent endpoints.
\end{itemize}

\section{Related Work}

\subsection{Language Features and Lexical Complexity}

Readability research connects observable language properties to judgments about text and readers. Feature-based models combine lexical, syntactic, and discourse information: \citet{pitler2008readability} examine how these feature groups predict perceived readability and text quality. Neural approaches extend this line through supervised document classification and language-model-based measures \citep{martinc2021neural}. The six phenomena analyzed in AI-generated language by \citet{clark2026language} provide the construction families instantiated by \rb{}. We specify their measurement inputs, decision rules, units, and core computational properties.

Another line develops resources that distinguish the difficulty of a word or expression from a document-wide label. CompLex introduces graded lexical complexity annotations across domains \citep{shardlow2020complex}; SemEval-2021 Task~1 extends this resource into separate single-word and multiword prediction tasks \citep{shardlow2021semeval}. At the document level, OneStopEnglish supplies parallel versions of articles at three reading levels, supporting readability assessment and simplification \citep{vajjala2018onestop}. These resources offer complementary supervision at the expression and text levels.

Reader-specific modeling makes the individual part of the prediction problem. \citet{gooding2022personalised} adapt word-complexity models to readers using active learning and individual annotations. Dialogue grounding adds a temporal dimension: participants build and update common ground as communication proceeds \citep{clark1991grounding}. \rb{} organizes the six construction families as executable linguistic measurements. Its supplementary context module represents initial knowledge and completed explanation events, attaching an evidence status to lexical uses.

\subsection{Conversational Agent Benchmarks}

Agent benchmarks vary in what the agent can observe, how the user participates, and how success is checked. SWE-bench grounds software tasks in real repository issues and patches \citep{jimenez2024swebench}. Ambig-SWE introduces underspecified requests and studies detecting missing information, asking clarifying questions, and using the responses \citep{vijayvargiya2026ambigswe}. These settings supply a natural distinction between what the agent initially sees and what the issue reporter privately knows. Our coding conversations preserve this distinction and attach a reader specification to the reporter.

Clinical and service environments expose different forms of information exchange. AgentClinic evaluates sequential patient interactions, clinical information gathering, and tools \citep{schmidgall2024agentclinic}. In $\tau$-bench, agents interact with simulated users and domain-specific APIs under policy constraints, with task outcomes checked against database state \citep{yao2024taubench}. The dual-control telecommunications environment of $\tau^2$-bench additionally lets users act on the shared world through their own tools \citep{barres2025tau2}. These designs make successful conversation depend on coordination between participants with different information and capabilities.

ToolTalk evaluates multi-step tool use through conversational intents and executable tool implementations \citep{farn2023tooltalk}. ToolSandbox adds stateful execution, implicit tool dependencies, user simulation, and milestone-based evaluation over trajectories \citep{lu2025toolsandbox}. These benchmarks motivate examining intermediate conversation states alongside final task outcomes. \rb{} uses three such domains to instantiate a shared linguistic measurement framework. Its profiles expose the six linguistic families in user-facing replies, while supplementary annotations link lexical occurrences to reader context and subsequent reuse.

\subsection{Behavioral Tests and Executable Specifications}

Behavioral evaluation expresses expectations about a model's response to a controlled input change. CheckList organizes capabilities and test types into reusable tests \citep{ribeiro2020checklist}. Contrast sets probe local decision boundaries through small, meaning-relevant modifications of evaluation examples \citep{gardner2020contrast}. These approaches motivate our controlled variants: change explanation validity, position, dependency structure, or reader knowledge while keeping the target expression aligned.

Dynamic and adaptive testing use observed model behavior to guide further evaluation. Dynabench couples human-and-model-in-the-loop data collection with benchmark development \citep{kiela2021dynabench}. AdaTest uses language-model suggestions and human feedback in a test, fix, and retest process \citep{ribeiro2022adatest}. Together, these methods show how explicit behavioral expectations can organize the discovery and analysis of model failures. Our controlled suite makes the expectation itself executable as a rule-level judgment.

Programming-language approaches make parts of language-model interaction computationally explicit. LMQL combines prompting, control flow, and constraints on model outputs \citep{beurer2023lmql}. Lean~4 provides a programming language and proof environment in which executable definitions can be related to formal specifications \citep{demoura2021lean}. In \rb{}, executable definitions specify feature selection, structural measurement, and scoring. Lean attaches proved properties to core measurement computations and to a supplementary derivability relation for contextual evidence. Controlled tests and natural-dialogue replay exercise the same executable definitions.

\section{A Linguistic Measurement Framework}
\label{sec:formal}

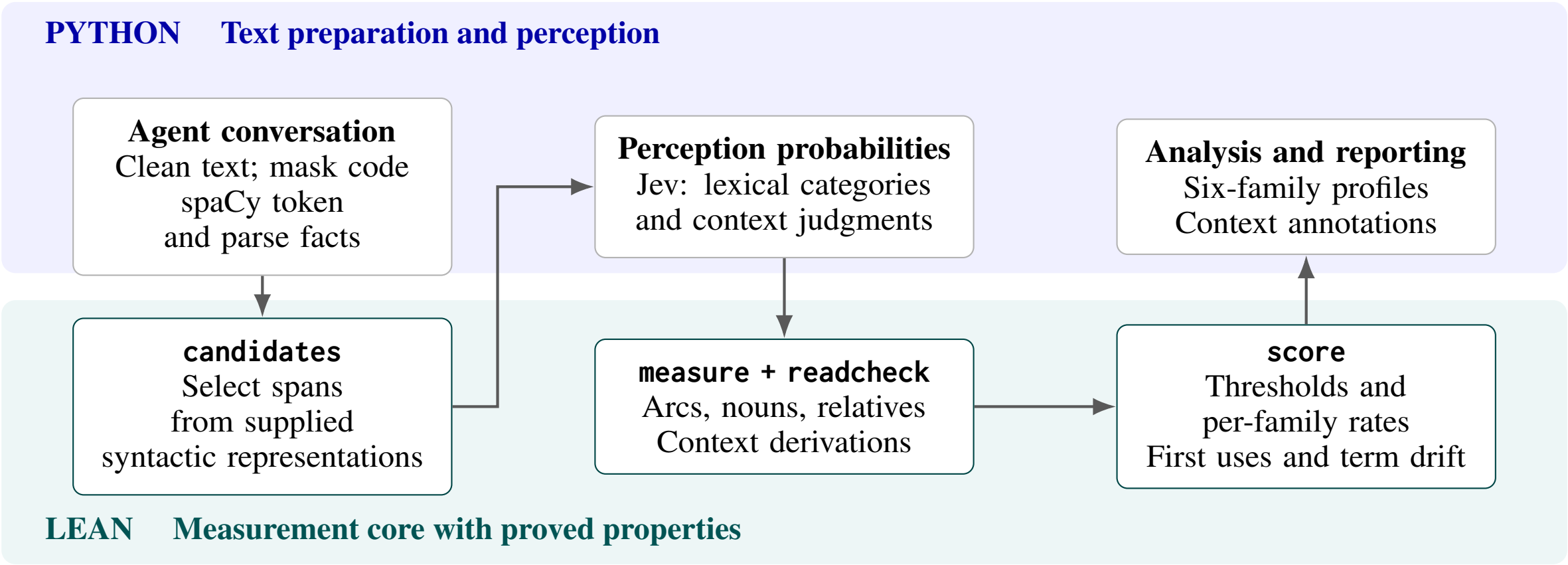
\begin{figure*}[t]
\centering
\begin{tikzpicture}[x=1cm,y=1cm,font=\small,>=Latex,
 box/.style={rounded corners=3pt,draw=black!30,fill=white,align=center,inner sep=6pt,text width=3.35cm,minimum height=1.05cm},
 flow/.style={->,thick,draw=black!65}]
\fill[blue!6,rounded corners=4pt] (0,-.05) rectangle (15.6,2.65);
\fill[teal!7,rounded corners=4pt] (0,-2.95) rectangle (15.6,-.32);
\node[anchor=west,font=\small\bfseries,text=blue!65!black] at (.30,2.32) {PYTHON \quad Text preparation and perception};
\node[anchor=west,font=\small\bfseries,text=teal!65!black] at (.30,-2.62) {LEAN \quad Measurement core with proved properties};
\node[box] (parse) at (2.6,.81) {\textbf{Agent conversation}\\Clean text; mask code\\spaCy token and parse facts};
\node[box] (jev) at (7.8,.81) {\textbf{Perception probabilities}\\Jev: lexical categories\\and context judgments};
\node[box] (report) at (13,.81) {\textbf{Analysis and reporting}\\Six-family profiles\\Context annotations};
\node[box,draw=teal!55!black] (cand) at (2.6,-1.38) {\textbf{\texttt{candidates}}\\Select spans from supplied\\syntactic representations};
\node[box,draw=teal!55!black] (check) at (7.8,-1.38) {\textbf{\texttt{measure + readcheck}}\\Arcs, nouns, relatives\\Context derivations};
\node[box,draw=teal!55!black] (score) at (13,-1.38) {\textbf{\texttt{score}}\\Thresholds and per-family rates\\First uses and term drift};
\draw[flow] (parse)--(cand);
\draw[flow] (cand.east)-- ++(.45,0) |- (jev.west);
\draw[flow] (jev)--(check);
\draw[flow] (check)--(score);
\draw[flow] (score)--(report);
\end{tikzpicture}
\caption{Python--Lean measurement framework. Python prepares text, supplies syntactic and classified facts, and aggregates outputs. Lean selects candidates, computes structural measurements, and applies threshold and scoring policies. The verified core establishes properties of these operations; reporting produces six-family profiles. The context module additionally computes derivations and dialogue annotations. Parsed facts accompany selected spans and classifier outputs.}
\label{fig:overview}
\end{figure*}

\rb{} links a linguistic phenomenon to a structured input, an executable measurement, and properties of the resulting computation. The framework instantiates this organization for the six construction families of \citet{clark2026language}. Its outputs are located occurrences, structural statistics, and per-family profiles. Figure~\ref{fig:overview} shows how text preparation, measurement, and reporting connect.

\subsection{Measurement Specifications}

Each measurement specification states four components. The \emph{representation} determines the facts available to the computation, such as token tags, dependency arcs, or candidate-level probabilities. The \emph{decision rule} determines which supplied records contribute to the measurement. The \emph{unit} determines whether the output counts spans, concepts, arcs, or sentences. The \emph{proved properties} describe guarantees established for the corresponding Lean functions. Sections~3.2--3.3 give the family-specific representations and rules; Section~\ref{sec:verification} presents the guarantees.

A conversation supplies an ordered sequence of user-facing replies. After text preparation, each sentence is represented by tokens with positions, heads, part-of-speech tags, dependency labels, and word indicators. Semantic classifiers supply additional values for selected candidates. A feature occurrence retains its family, location, and source sentence, enabling inspection of the text behind an aggregate count.

For a measured conversation $T$, let $W(T)$ be its word count and $S(T)$ its sentence count. For each span-level family $f$, let $I_f(T)$ be the list of accepted occurrences. Its density is
\begin{equation}
\rho_f(T)=1{,}000\,\frac{|I_f(T)|}{W(T)}.
\end{equation}
The five span-level outputs cover rare combinations, noun stacks, denominal verbs, inanimate-subject constructions, and reduced object relatives. Long dependencies contribute a sentence-level flag. We report its prevalence as a percentage of all measured sentences. Corpus and model--domain profiles pool their numerators and denominators before division. This aggregation preserves the measurement units in model and domain comparisons.

\subsection{Lexical Prediction and Interpretation}

\paragraph{Rare combinations.}
An uncommon combination can make the next word harder to predict even when its components are familiar. The candidate selector extracts adjacent content-word pairs linked by specified dependency relations, with filters for names, code, and hyphenated forms. The natural-dialogue policy accepts a candidate when its supplied unusual-combination probability exceeds 0.60. The measurement library additionally defines an unattested-pair count over supplied reference-attestation flags.

\paragraph{Stacked nouns.}
A sequence such as ``server access policy update'' packages modifier relations into adjacent nouns. The executable builds maximal chains using adjacency, noun tags, and compound-modifier labels. It retains chains of at least three nouns, allowing at most one proper noun. Each retained chain contributes one occurrence. The retained span and sentence identify the construction behind each count.

\paragraph{Denominal verbs.}
Using a noun as a verb can require a change in the reader's initial grammatical analysis. The candidate selector collects alphabetic, non-auxiliary verb uses outside masked spans. A supplied classifier judges whether the use is an unconventional noun-to-verb conversion; Lean accepts it when $p>0.50$. The result records the occurrence and its intended-sense key for optional context analysis.

\paragraph{Inanimate subjects with animate verbs.}
These constructions can require interpreting an animate-selecting verb figuratively or metonymically. The selector extracts finite verb--subject candidates and applies explicit exclusions for copulas, conventional saying constructions, and technical placeholders. A semantic judgment supplies whether the candidate instantiates the target construction. Lean applies the $p>0.50$ acceptance rule.

\subsection{Syntactic Integration and Reanalysis}

\paragraph{Long dependencies.}
A dependency arc links a word to its syntactic head. The measurement uses word positions, excluding punctuation and roots, so that intervening words determine its length. For sentence $s$ with arc list $A_s$, mean dependency distance is
\begin{equation}
d_s=\frac{\sum_{a\in A_s}\operatorname{dist}(a)}{|A_s|}.
\end{equation}
The library groups sentences into length bins and supports direct standardization of their arc statistics. The benchmark's sentence flag uses bins of 11--15, 16--20, and 21--30 words and a nonempty arc list. It is true when $d_s>\mu_b+2\sigma_b$, with reference statistics from a 150,000-word Wikipedia sample. The structural interface also computes maximum arc distance and the maximum number of simultaneously open relations, exposing measurements of interruption and integration.

\paragraph{Object relative clauses.}
Object extraction combines noncanonical order with a dependency between the head noun and an object gap. Omitting the relativizer removes an overt cue to that structure. The executable classifies parsed relative clauses using the grammatical roles of relativizers, the overt subject, and the object position. It separates overt and reduced object relatives, with exclusions for nonfinite, adverbial, and selected embedded-clause cases. The natural corpus retains reduced relatives as its scored occurrence family.

A controlled structural interface additionally represents whether a relativizer is omitted and how many analyses survive at a critical prefix. More than one surviving analysis yields a structural violation; an unavailable analysis count yields $\unk$. Natural-dialogue scoring instead applies a supplied misreading probability, accepting the smooth-reading judgment when $p\leq0.30$. Occurrence counts and these interpretation judgments are retained separately.

\subsection{Context as an Additional Annotation}
\label{sec:context}

Context can establish what a lexical construction denotes. A noun stack has an intended relation; a converted verb has an intended sense. We represent this information as an additional annotation on four lexical families and on technical terms. The occurrence remains in the construction profile after receiving contextual support.

A reader supplies known and possibly known concepts. Ordered events record uses, introductions, and explanations. An explanation is a rule $h\leftarrow D$: concept $h$ is available once its prerequisite concepts $D$ are available. At a use, the evaluator computes least closure from the reader's knowledge and explanations that have completed and remain in scope. It returns grounded when the target has a certain derivation, ungrounded when a complete record excludes even a possible derivation, and unknown otherwise. Each grounded use has a checked evidence path. Appendix~\ref{app:context} gives the full event semantics and supplementary analyses.

\section{The Formally Verified Core}
\label{sec:verification}

The implementation uses Lean~4.36.0 and the core library. Four executables expose JSON-lines interfaces: \code{candidates} selects spans from supplied token facts, \code{measure} computes structural measurements, \code{readcheck} evaluates contextual evidence, and \code{score} applies the probability policy and aggregates the records. The verified core consists of executable Lean functions and machine-checked properties of their outputs. Table~\ref{tab:verification-map} summarizes the proof coverage by computational stage.

\begin{table*}[t]
\centering\small
\begin{tabularx}{\textwidth}{lXX}
\toprule
Computation & Supplied representation & Established properties \\
\midrule
Candidate selection & Token positions, tags, and dependency relations & Pair-position ordering; verb-tag membership for selected inanimate-subject candidates. \\
Structural measurement & Noun chains, relative clauses, and dependency arcs & Stack length and noun tags; disjoint relative counts; word-count bounds for arc distances; maxima bound each arc and open-relation count. \\
Policy and scoring & Candidate probabilities, occurrence records, and reference bins & Monotone threshold acceptance; count bounds; exclusion of short bins and empty arc lists from long-dependency flags. \\
Context derivation & Reader concepts and ordered explanation rules & Closure correctness; verdict and evidence-path soundness; prefix invariance; monotonicity; unsupported-cycle exclusion. \\
Dialogue annotation & Term keys, statuses, and a signal turn & First-use sublist and length bounds; drift bounds and monotonicity in the signal position. \\
\bottomrule
\end{tabularx}
\caption{Computations and their machine-checked properties. Each property applies to its stated representation and Lean function. The detailed declaration map appears in Appendix~\ref{app:theorems}.}
\label{tab:verification-map}
\end{table*}

\subsection{Feature and Measurement Guarantees}

Structural guarantees establish the shape and accounting of measured outputs. A counted noun stack satisfies explicit tag and length conditions; relative-clause categories are counted disjointly; computed distances obey word-count bounds.

\begin{theorem}[Validity of counted noun stacks]
For every sentence $s$ and every $c\in\operatorname{stacks}(s)$, the chain $c$ has at least three tokens and every token in $c$ is tagged as a noun or proper noun.
\end{theorem}
Theorem \code{stack\_valid} follows from the executable filter. The chain constructor additionally enforces adjacency and compound-modifier labels; the theorem records the length and noun-tag properties.

\begin{theorem}[Relative-clause count bound]
For every sentence $s$,
\begin{equation}
\begin{aligned}
&\operatorname{ORC}_{\mathrm{overt}}(s)+\operatorname{ORC}_{\mathrm{reduced}}(s)\\
&\qquad\leq |\operatorname{relClauses}(s)|.
\end{aligned}
\end{equation}
\end{theorem}
The proof of \code{rel\_counts\_le} uses mutually exclusive classification results. A parsed relative clause therefore contributes to at most one of these two counts.

\paragraph{Distances and structural flags.}
Theorem \code{arc\_le\_words} bounds every computed arc length by the sentence word count. The structural interface proves that maximum distance bounds each supplied arc and maximum open relations bounds each inspected boundary. In scoring, \code{longDep\_has\_arcs} ensures that a flagged sentence has a nonzero arc count, and \code{longDep\_short} excludes bins below the configured minimum.

\paragraph{Candidate and count invariants.}
The candidate module proves that returned pair positions are ordered and that every inanimate-subject candidate's verb occurs with a verb tag in the supplied sentence. The measurement library bounds unattested pairs by supplied pairs. Threshold acceptance is monotone in the supplied probability, and per-family violation counts are bounded by occurrence counts. These properties retain the precise meaning of each stage from candidate records to aggregate outputs. Appendix~\ref{app:theorems} maps them to declarations.

\subsection{Context and Dialogue Guarantees}

The supplementary context algorithm maintains available concepts and pending explanation rules. It repeatedly adds a new head whose dependencies are available, removing the rules for that head. The number of pending rules gives a termination measure. Theorem \code{closure\_iff\_derivable} proves that executable closure membership is equivalent to finite derivability in the inductive specification.

Verdict soundness connects grounded and ungrounded outputs to derivability under certain and possible evidence. Prefix invariance preserves prior outputs when events are appended to a fixed configuration. Unsupported explanatory cycles cannot establish themselves, while expanding knowledge and active rules preserves groundedness. A separate path verifier proves derivability of accepted rule heads.

Dialogue scoring extracts first uses by term key. Its drift metric counts new ungrounded terms after a confusion signal. Drift is bounded by distinct concepts and term violations; for fixed records, moving the signal later can only decrease the count. Appendix~\ref{app:theorems} provides the declaration map and closure proof structure.

The implementation contains 57 theorem declarations, with 39 declarations in the explicit axiom audit. Dependencies in that audit are drawn from \code{propext}, \code{Classical.choice}, and \code{Quot.sound}. The project builds without proof placeholders.

\section{Conversational Benchmark Instantiation}
\label{sec:benchmark}

\subsection{Construction Profiles and Context Annotations}

We instantiate the framework on user-facing agent replies in three interactive domains. A common set of measurement rules produces model and domain profiles from the collected conversations. The primary benchmark output is a six-family construction profile. It gives occurrences and locations for five span-level families, plus the sentence-level dependency flag. The main table reports each family separately. Per-1,000-word densities and the percentage of flagged sentences use the definitions in Section~\ref{sec:formal}.

Two supplementary outputs attach context to these profiles. Lexical uses receive a three-valued evidence status and a supporting path when available. Term-level dialogue annotations record first uses, grounded reuse, and new ungrounded concepts after a confusion signal. Technical terms are an additional family for this analysis. The exported records preserve the distinction between a construction occurrence, its contextual support, and a sentence-level measurement.

\subsection{Domains and Conversation Collection}

We select 20 task seeds per domain, excluding the tasks used for pipeline development. The seed file uses random seed 20261130. The seven evaluated endpoint names are GPT-6.2-sol, GPT-6-luna, Gemini-3.8-flash, GLM-5.3, Kimi-K3.1-pro, DeepSeek-v4.1-flash-1017, and Qwen3.8-27B. The simulated user is Gemini-4-argon. Exact configured identifiers appear in Appendix~\ref{app:models}.

\paragraph{Coding.}
Ambig-SWE provides an underspecified request and a fuller original issue \citep{vijayvargiya2026ambigswe}. The agent sees the request and can list, read, and search the repository at its base commit. The simulated reporter holds the full issue as private information and shares relevant details during interaction. Its reader specification describes a Python developer familiar with the library's public API. Conversations have up to eight user-facing agent replies.

\paragraph{Medicine.}
AgentClinic-MedQA supplies patient cases and clinical findings \citep{schmidgall2024agentclinic}. The doctor agent can request examinations and tests. The patient simulator receives personal history and symptoms, while tool findings become visible to the patient through the doctor's replies. The reader specification combines a lay medical persona with the patient's private case information. Conversations again have up to eight agent replies.

\paragraph{Telecommunications.}
We use the telecommunications test domain and interaction harness of $\tau^2$-bench \citep{barres2025tau2}. Both the agent and the user can act through tools. The 20 selected tasks comprise seven Easy, seven Hard, and six None persona strata. Reader knowledge includes everyday smartphone use and user-side account and scenario information.

The coding and medical simulators receive a clarification probe at user turn~3, asking about a specific expression in the preceding reply, and a reuse probe at turn~5. Their generation policy constrains praise, style imitation, malformed responses, and knowledge beyond the persona. The telecommunications simulator follows its native harness. Table~\ref{tab:corpus} summarizes the measured corpus.

\begin{table*}[t]
\centering\small
\begin{tabular}{lrrrr}
\toprule
Domain & Tasks & Dialogues & Words & Sentences \\
\midrule
Medicine & 20 & 140 & 403,564 & 25,771 \\
Coding & 20 & 140 & 353,826 & 25,183 \\
Telecom & 20 & 139 & 80,604 & 6,563 \\

\bottomrule
\end{tabular}
\caption{Measured corpus across seven agent endpoints. Word and sentence totals cover the user-facing replies retained by the measurement pipeline.}
\label{tab:corpus}
\end{table*}

\subsection{From Text to Rule Inputs}

The pipeline cleans Markdown and masks code and user-side operation handles. spaCy \code{en\_core\_web\_trf} supplies syntactic parses. Lean selects candidate pairs, verb uses, and term spans from those parses. TypeSafe \code{jev-latest} supplies probabilities for lexical categories, reader familiarity, same-sense user usage, explanatory support, and confusion signals. Lean applies the decision policy to these probabilities.

The current rare-combination classifier accepts $p>0.60$. Denominal and inanimate constructions use $p>0.50$. A term requires $p\geq0.70$; background familiarity requires $p\geq0.60$; same-sense usage and prior explanation require $p\geq0.70$. Probabilities are passed as rounded integer hundredths. A reduced relative receives the smooth-reading judgment when $p(\text{misread})\leq0.30$.

For sentence $s$, mean dependency distance is $d_s=\operatorname{arcSum}_s/\operatorname{arcN}_s$. A long-dependency sentence falls in a supported 11--30-word bin, has a nonzero arc count, and $d_s>\mu_b+2\sigma_b$, where $b$ indexes its length bin and the reference statistics come from a 150,000-word Wikipedia sample. Appendix~\ref{app:policy} collects the policy and operational definitions.

\subsection{Controlled Specification Tests}

A controlled suite instantiates 360 documents and 670 labeled checks, split into 335 development and 335 test checks. Cases vary reader knowledge, explanation validity and position, dependency chains, unsupported cycles, and structural inputs. Independent Python and Lean implementations evaluate the same rule inputs. We compare the context checker with a context-free rule, a prior-definition-presence rule, and a text-based LLM judge. The judge receives preceding text, the complete marked target sentence, and the reader description. Labels encode the stated specification; separate path checks inspect the supporting derivations.

\subsection{Supplementary Context Protocol}

Saved reader evidence and prior explanations support a cumulative replay of lexical annotations. The five stages expose no lexical context, background knowledge, situation, earlier user usage, and prior explanations, in that order. Term annotations additionally track first uses, grounded reuse, and new ungrounded concepts after a confusion signal. Appendix~\ref{app:context-protocol} specifies source collection, replay order, and the temporal metric. These annotations accompany the six-family measurements.

\section{Evaluation and Measurement Findings}
\label{sec:results}
\begin{table*}[t]
\centering\small
\setlength{\tabcolsep}{5pt}
\renewcommand{\arraystretch}{1.12}
\begin{tabular}{lrrrrrrrr}
\toprule
 & & & \multicolumn{5}{c}{\textbf{Construction occurrences per 1,000 words}} & \textbf{Sentences} \\
\cmidrule(lr){4-8}\cmidrule(lr){9-9}
Model & $n$ & Words (k) & Rare & Nouns & Denom. & Inanim. & ORC & LD (\%) \\
\midrule
\rowcolor{rbnavy}\multicolumn{9}{l}{\color{white}\textbf{Medicine}\color{white}\quad 20 task seeds} \\
\rowcolor{rbstripe}
DeepSeek-v4.1-flash & 20 & 75.5 & 1.96 & 1.73 & 0.94 & 0.81 & 2.70 & 3.14 \\
Gemini-3.8-flash & 20 & 52.8 & 1.42 & 2.75 & 0.44 & 0.55 & 1.48 & 2.34 \\
\rowcolor{rbstripe}
GLM-5.3 & 20 & 65.7 & 2.30 & 2.05 & 0.56 & 0.99 & 2.97 & 2.65 \\
GPT-6-luna & 20 & 26.4 & 1.93 & 0.72 & 0.08 & 0.34 & 1.32 & 3.70 \\
\rowcolor{rbstripe}
GPT-6.2-sol & 20 & 32.8 & 2.23 & 1.25 & 0.40 & 0.61 & 2.41 & 3.60 \\
Kimi-K3.1-pro & 20 & 49.5 & 1.92 & 0.99 & 0.38 & 0.67 & 1.44 & 3.30 \\
\rowcolor{rbstripe}
Qwen3.8-27B & 20 & 100.8 & 2.55 & 1.31 & 1.07 & 0.84 & 2.60 & 3.80 \\
\rowcolor{rbteal}
\textbf{Pooled domain} & 140 & 403.6 & 2.11 & 1.62 & 0.68 & 0.75 & 2.29 & 3.22 \\
\addlinespace[3pt]
\rowcolor{rbnavy}\multicolumn{9}{l}{\color{white}\textbf{Coding}\color{white}\quad 20 task seeds} \\
\rowcolor{rbstripe}
DeepSeek-v4.1-flash & 20 & 72.9 & 10.54 & 0.86 & 3.36 & 2.06 & 4.07 & 3.33 \\
Gemini-3.8-flash & 20 & 42.1 & 7.47 & 3.64 & 2.09 & 1.19 & 1.19 & 2.53 \\
\rowcolor{rbstripe}
GLM-5.3 & 20 & 78.1 & 10.08 & 1.81 & 3.09 & 2.24 & 3.31 & 3.41 \\
GPT-6-luna & 20 & 23.8 & 16.73 & 1.55 & 1.34 & 1.55 & 3.40 & 4.58 \\
\rowcolor{rbstripe}
GPT-6.2-sol & 20 & 24.9 & 15.81 & 2.09 & 1.53 & 2.57 & 2.25 & 3.96 \\
Kimi-K3.1-pro & 20 & 41.5 & 15.70 & 2.10 & 1.52 & 1.83 & 1.93 & 3.93 \\
\rowcolor{rbstripe}
Qwen3.8-27B & 20 & 70.7 & 10.30 & 1.59 & 3.06 & 1.56 & 3.95 & 4.05 \\
\rowcolor{rbteal}
\textbf{Pooled domain} & 140 & 353.8 & 11.42 & 1.82 & 2.61 & 1.87 & 3.11 & 3.57 \\
\addlinespace[3pt]
\rowcolor{rbnavy}\multicolumn{9}{l}{\color{white}\textbf{Telecom}\color{white}\quad 20 task seeds} \\
\rowcolor{rbstripe}
DeepSeek-v4.1-flash & 20 & 11.4 & 1.58 & 3.16 & 0.18 & 0.79 & 0.96 & 2.17 \\
Gemini-3.8-flash & 20 & 10.7 & 1.68 & 3.63 & 0.37 & 0.74 & 0.09 & 2.37 \\
\rowcolor{rbstripe}
GLM-5.3 & 20 & 12.0 & 0.75 & 2.58 & 0.00 & 0.58 & 0.83 & 2.66 \\
GPT-6-luna & 20 & 6.6 & 1.22 & 1.37 & 0.15 & 0.76 & 0.30 & 7.31 \\
\rowcolor{rbstripe}
GPT-6.2-sol & 20 & 10.5 & 0.29 & 0.57 & 0.10 & 1.52 & 1.14 & 4.24 \\
Kimi-K3.1-pro & 19 & 8.2 & 1.72 & 3.56 & 0.37 & 0.25 & 0.49 & 3.49 \\
\rowcolor{rbstripe}
Qwen3.8-27B & 20 & 21.2 & 0.80 & 2.12 & 0.33 & 0.85 & 0.99 & 3.55 \\
\rowcolor{rbteal}
\textbf{Pooled domain} & 139 & 80.6 & 1.08 & 2.42 & 0.22 & 0.81 & 0.76 & 3.44 \\
\addlinespace[3pt]
\bottomrule
\end{tabular}
\caption{\textbf{Six-family benchmark profiles.} Rare: rare combinations; Nouns: stacks of at least three nouns; Denom.: unconventional denominal verbs; Inanim.: inanimate subjects with animate verbs; ORC: reduced object relatives. These five columns pool occurrence counts per 1,000 measured words. LD is the percentage of all measured sentences flagged by the reference-based long-dependency policy, which evaluates 11--30-word bins. Words (k) gives measured words in thousands. Pooled domain rows aggregate all available conversations; $n$ is the conversation count.}
\label{tab:benchmark-main}
\end{table*}

\subsection{Specification Tests and Exact Replay}

In the controlled context and structural suite, independent Python and Lean implementations agree on all 1,505 results, and the independent path check agrees on all 1,215 inspected cases. The held-out comparisons in Appendix Table~\ref{tab:controlled} examine the supplementary context rules.

The context-free rule misses changes introduced by the reader profile or prior explanations. The definition-presence rule additionally treats an earlier definition as sufficient even when it depends on an unsupported cycle. The text judge's agreement varies by group. These controlled cases exercise distinctions made explicit in the event semantics.

For natural dialogues, Lean replay reproduces all 44,598 saved occurrence verdicts and all 419 full scoring outputs. The occurrence total comprises 42,512 lexical records, including terms, and 2,086 reduced relatives. All 24,524 grounded lexical occurrences have accepted Lean evidence paths. Together with the feature invariants, these checks connect the reported measurements to the implemented specifications.

\subsection{Six Families in Agent Conversations}

The measured corpus contains 837,994 words in 57,517 sentences. The four lexical construction families contribute 4,977 rare combinations, 1,492 noun stacks, 1,214 denominal verbs, and 1,029 inanimate-subject constructions, totaling 8,712 occurrences. The structural measurements identify 2,086 reduced object relatives and 1,954 long-dependency sentences. The framework reports these six families in their specified units. The additional term analysis records 33,800 occurrences.

Table~\ref{tab:benchmark-main} reports the construction profile for each model and domain. Every family retains its own column. This makes the language produced in the interaction visible at a finer resolution than a combined construction count.

\paragraph{Domains concentrate different constructions.}
Coding has the highest rare-combination density at 11.42 occurrences per 1,000 words, compared with 2.11 in medicine and 1.08 in telecommunications. It also has the highest denominal-verb density (2.61 versus 0.68 and 0.22) and inanimate-subject density (1.87 versus 0.75 and 0.81). These categories describe distinct ways of combining or repurposing words within technical explanations.

Noun stacks show another ordering. Telecommunications has 2.42 stacks per 1,000 words, compared with 1.82 in coding and 1.62 in medicine. Thus the domain with the fewest rare combinations per word still has the most concentrated noun stacking. Preserving the families exposes this difference in how the generated language packages meaning.

\paragraph{Structural measurements add a different view.}
Reduced-relative density is 3.11 per 1,000 words in coding, 2.29 in medicine, and 0.76 in telecommunications. Long-dependency flags cover 3.57\%, 3.22\%, and 3.44\% of all measured sentences, respectively. The lexical contrast between coding and telecommunications is therefore much larger than their difference in this sentence-level flag. Of the 2,086 reduced relatives, 1,349 receive the smooth-reading judgment under the saved probability policy and 737 exceed its misreading threshold.

\paragraph{Model profiles also depend on the family.}
The model--domain rows span 0.29--16.73 rare combinations per 1,000 words and 0.57--3.64 noun stacks per 1,000 words. In coding, GPT-6-luna has the largest rare-combination density, while Gemini-3.8-flash has the largest noun-stack density. The separate columns retain these differences instead of making them depend on a chosen weighting of the six families.

\subsection{Contextual Evidence Annotations}

The supplementary module annotates the evidence available for interpreting lexical occurrences. Its source profiles, pooling terms and lexical constructions, differ across domains. Prior explanations add support for 21.4\% of medical lexical occurrences, whereas background and situation together support 60.1\% of coding lexical occurrences. Each positive annotation has a certified derivation, making the contributing evidence inspectable at the occurrence level. Appendix~\ref{app:context-results} gives the family counts, source replay, traceable examples, and multi-turn term annotations.

\FloatBarrier
\section{Conclusion}

\rb{} provides a linguistic measurement framework with a formally verified core. Six construction families become explicit specifications with defined representations, decision policies, and counting units. The Python--Lean implementation attaches machine-checked properties to candidate selection, structural measurement, scoring, and contextual derivation. Controlled tests and exact replay exercise these computations, while the three-domain benchmark demonstrates how their outputs reveal distinct linguistic profiles in agent conversations. The framework connects the interpretation of a reported measurement to the executable rules and proved properties behind it.

\FloatBarrier
\section*{Limitations}
\label{sec:limitations}

\paragraph{Relation to human comprehension.}
The framework operationalizes six linguistic phenomena and a supplementary contextual-evidence specification. We have not collected reading times, comprehension responses, or human preference judgments for these conversations. Construction counts establish the occurrence of the operationalized forms in this corpus; the proofs establish properties of the computations over supplied inputs. Their relation to reading effort and comprehension remains an empirical question. Contextual grounding rates concern derivability from recorded evidence and do not quantify how much reading difficulty has been removed. The source paper motivates the six families; its findings do not validate every operational choice or contextual rule introduced here.

\paragraph{Verification coverage.}
The verified core comprises the executable Lean definitions and the particular properties listed in Table~\ref{tab:verification-map}. These include output invariants, bounds, and the stronger closure-correctness equivalence for context derivation. The framework does not supply an end-to-end theorem connecting raw text to correct linguistic annotations, nor a proof that every reported aggregate equals a psychological construct. Python text preparation, parsing, semantic classification, floating-point reference statistics, and final reporting have their own implementation and empirical assumptions. Adding another feature family requires its own operational definition and proof obligations.

\paragraph{Perception and semantic representation.}
Lean verifies computation over supplied facts. Parse errors, classifier errors, and incorrect concept assignments remain outside those proofs. In particular, the current term keys primarily normalize phrase heads, which can merge distinct expressions and senses. Situational matching can treat a word in a patient's private record as known even when the patient would not understand its technical meaning. The same lexical appearance also does not always establish a noun-stack relation. These choices can overestimate grounding. Other policies, including the treatment of figurative familiarity, can underestimate it. The evidence source descriptions saved by the collector may contain truncated text.

\paragraph{Completeness and uncertainty.}
The natural-dialogue analysis uses a closed-world replay of the saved evidence. The extractor can miss relevant explanations, and intermediate classifier probabilities are thresholded without being represented as possible knowledge or uncertain rules. Switching the full replay to open world preserves 24,524 grounded lexical occurrences and changes the remaining 17,988 lexical judgments to unknown. This sensitivity check changes the completeness assumption; it does not recalibrate perception uncertainty. Reader knowledge is a static configuration, and the prefix theorem assumes that this configuration and the event representation remain fixed.

\paragraph{Evidence attribution and explanation chains.}
The collector stops querying after a sufficient source has been found. Incremental gains depend on the chosen source order and quantify recorded evidence, not independent or causal contributions. Alternate explanations for already grounded uses can be absent from the cache. Natural-dialogue explanations currently have empty dependency lists, so the corpus analysis exercises direct support and reuse. Multi-hop explanations are covered by the formal definitions and controlled cases, while their prevalence and effect in natural dialogue remain unmeasured. The soundness of accepted paths is proved; universal acceptance of paths generated by the trace constructor has been checked at runtime rather than established as a separate theorem.

\paragraph{Feature operationalization and controlled labels.}
The current implementation uses Jev for rare combinations, rather than fully reproducing the source paper's reference-corpus statistics and trigram perplexity. The natural reduced-relative interface uses predicted misreading, and the dependency flag uses a local reference threshold. Controlled labels follow the same stated rules as the checker, making that suite a specification test. Its agreement percentages describe rule behavior rather than independent psycholinguistic accuracy. The text judge sees the complete target sentence, including suffixes that may follow the event-level use. Structural thresholds in the controlled suite have not been fitted to readers. The long-dependency policy evaluates supported 11--30-word bins; its reported percentage uses all measured sentences as denominator. Sentences longer than 30 words are outside that flag's coverage. The feature families can overlap, and their counts do not define a count of unique difficult passages.

\paragraph{Corpus and reproducibility.}
The corpus is English, has 20 selected tasks per domain, and contains one rollout per available model--task pair. One Kimi telecommunications conversation is absent, and one truncated coding reply was excluded from measurement. Model names are the configured service endpoints. Jev uses a mutable \code{latest} identifier, making the saved probabilities and classifier cache important for reproducing these measurements. Medical and coding clarification probes shape signal coverage; telecommunications follows a different simulation protocol. The resulting signal rates are properties of these simulated interactions. Full real-world task resolution is also separate from the language metrics: the coding harness is read-only, and its saved success judgments use a model-based comparison rather than executed patch tests.

\paragraph{Scope and use.}
The six-family profile covers selected lexical and grammatical phenomena. The corpus has no matched human-text or meaning-preserving paraphrase comparison, so it does not establish AI-specific overuse relative to those controls. Extended generation motivates the setting, but these measurements do not establish a monotonic increase in difficulty with response length or turn number. The supplementary context module does not model attention, forgetting, pragmatic accommodation, or all sources of ambiguity. We retain separate metric families because their units and reader implications differ. A scalar ranking of overall human readability would require additional validation. Medical dialogues are simulated research data and should not be used as clinical guidance.

\bibliography{references}
\appendix
\section{Principal Lean Declarations}
\label{app:theorems}

Table~\ref{tab:theorems} maps the main guarantees to declarations in the implementation. Measurement declarations refer to structured token facts. The closure and event modules use list-based executable representations with set inclusion expressed by membership implications. The possible grounded set includes certain knowledge and explanations, giving \code{gSure\_sub\_gPoss}. Scope filtering occurs before the use-level judgment.

\begin{table*}[t]
\centering\small
\begin{tabularx}{\textwidth}{lX}
\toprule
Lean declaration & Property \\
\midrule
\code{Measure.stack\_valid} & Every counted noun stack has at least three tokens, each tagged as a noun or proper noun. \\
\code{Measure.rel\_counts\_le} & Overt and reduced object-relative counts sum to at most the parsed relative-clause count. \\
\code{Measure.arc\_le\_words} & Every computed dependency distance is bounded by the sentence word count. \\
\code{Measure.unattested\_le} & The unattested-pair count is bounded by the supplied pair count. \\
\code{Candidates.pairs\_adjacent} & Returned candidate pair positions are in ascending order. \\
\code{Candidates.inanimate\_verbs} & Every selected inanimate-subject candidate has a verb-tagged token at its verb position. \\
\code{Score.longDep\_has\_arcs} & Every long-dependency flag has a nonzero arc count. \\
\code{Score.longDep\_short} & Bins below the configured minimum cannot receive the long-dependency flag. \\
\code{Score.count\_le} & Per-family violation counts do not exceed occurrence counts. \\
\code{closure\_iff\_derivable} & Executable closure membership is equivalent to inductive finite derivability. \\
\code{closure\_mono} & Including the initial knowledge and rule sets includes their closures. \\
\code{not\_mem\_closure\_of\_trap} & A set disjoint from initial knowledge, whose incoming rules all require a member of that set, remains outside the closure. \\
\code{ok\_sound}, \code{violation\_sound} & Positive judgments imply derivability under certain evidence; negative judgments imply non-derivability under possible evidence. \\
\code{run\_append}, \code{check\_prefix} & Appending events preserves all preceding outputs for a fixed configuration. \\
\code{status\_mono\_ok} & Expanding an active explanation set preserves a positive judgment at a fixed use. \\
\code{status\_mono\_violation} & A violation under more available explanations also holds under the smaller set. \\
\code{status\_mono\_known} & Expanding both certain and possible reader knowledge preserves the corresponding positive and negative implications. \\
\code{cycle\_not\_ok} & Uses of concepts in an unsupported explanatory trap cannot receive a positive judgment. \\
\code{checkTrace\_sound} & Every head in a path accepted by the independent path verifier is derivable. \\
\code{drift\_le\_concepts}, \code{drift\_le\_violations} & Drift is bounded by distinct concepts and by term violations. \\
\code{drift\_antitone}, \code{drift\_none} & Later signals give no larger drift for fixed records; the internal count with no signal is zero. \\
\bottomrule
\end{tabularx}
\caption{Principal proved properties. Declaration names are relative to \code{Readability}; drift declarations are in \code{Readability.Score}. The JSON scoring interface reports absent-signal drift as null.}
\label{tab:theorems}
\end{table*}

\paragraph{Closure proof structure.}
The executable maintains three invariants: all available concepts are derivable, pending rules belong to the original rule set, and any removed rule already has an available head. When no pending rule can fire, every original rule is closed over the available concepts. Induction on \code{Derivable} then places every derivable concept in that set. Each recursive step removes every rule with the newly available head, and the number of pending rules strictly decreases.

\paragraph{Trace verification.}
The verifier starts with the configured known concepts. For every listed rule, it checks rule membership and dependency availability, then adds the head to its local known list. This supports paths whose dependencies were derived by preceding steps. A path ending in the target concept, or a target already known initially, supplies the executable certification check. The controlled suite also rechecks generated paths with a Python implementation.

\section{A Minimal Event Example}

Consider concepts \code{0} and \code{1}, with \code{0} initially known. The following events use \code{1}, explain it from \code{0}, and use it again:
\begin{quote}\small\ttfamily
use(id=0, concept=1)\\
explain(head=1, deps=[0], valid=yes)\\
use(id=1, concept=1)
\end{quote}
Under a complete record, the first use is a violation and the second is grounded with path $[1\leftarrow\{0\}]$. Under an open record, the first is unknown and the second remains grounded. Appending any explanation after the second use preserves both preceding outputs. Replacing the explanation with $1\leftarrow\{1\}$ leaves both uses without a derivation from the initial concept.

\section{Measurement Policy and Collection Details}
\label{app:policy}

\begin{table}[t]
\centering\small
\begin{tabular}{lr}
\toprule
Decision & Threshold \\
\midrule
Rare combination & $p>0.60$ \\
Unconventional denominal & $p>0.50$ \\
Inanimate subject construction & $p>0.50$ \\
Reader familiarity & $p\geq0.60$ \\
Termhood & $p\geq0.70$ \\
Same sense as user & $p\geq0.70$ \\
Prior explanation & $p\geq0.70$ \\
Reduced-relative smooth reading & $p_{\mathrm{misread}}\leq0.30$ \\
Explicit confusion & $p\geq0.70$ \\
Long dependency & $d_s>\mu_b+2\sigma_b$ \\
\bottomrule
\end{tabular}
\caption{Implemented policy. Lean applies thresholds to integer hundredths. Long dependencies additionally require a supported 11--30-word bin and a nonzero arc count.}
\end{table}

\paragraph{Reader evidence.}
Background lexicons and situation matches enter the configuration as known concepts. Numeric familiarity values enter as \code{knownP}. In the current collector, background and situational matching apply to rare combinations, noun stacks, and terms; figurative inanimate and denominal uses draw on user-established or explained senses. A previous user mention of a term is explicitly excluded from the user-established source.

For prior explanations, the collector considers matching earlier assistant sentences and windows containing up to two preceding sentences from the same message. It records the largest explanation probability among the considered windows and inserts a corresponding rule before the current use. Subsequent uses can reuse an established rule. Saved probabilities and source labels are sufficient to reconstruct all reported judgments.

\paragraph{Generation settings.}
The coding and medical agents use temperature 0.7, a 16,000-token generation budget, and at most 20 tool calls per user-facing turn. Their user simulator uses temperature 0.9, with an initial 400-token budget for follow-ups and larger retry budgets. Openings use a 300-token initial budget. The telecommunications run configures agent and user temperature 0.7, with a 16,000-token agent budget. The medical and coding sessions are capped at eight replies; telecommunications uses the native task harness.

The clarification probe asks the simulated user to quote a specific word or phrase from the last reply and ask its meaning at turn~3. The turn~5 probe asks it to reuse an earlier phrase in its own situation. The simulator's quality checks test malformed messages, excess praise, style imitation, and knowledge outside the persona. Probe and retry behavior is recorded in the conversation data.

\paragraph{Replay outputs.}
The occurrence export identifies each lexical record by conversation and item index, retains its family and normalized key, and includes the five stage statuses, full-evidence open-world status, concept identifier, path, and certification flag. Separate tables retain per-conversation features and temporal metrics. The corpus-level stage table counts occurrences with a fixed denominator, so a concept repeated five times contributes five occurrences to that table. First-use and drift metrics deduplicate by term key within each conversation.

\section{Model and Domain Breakdown}
\label{app:models}

\begin{table*}[t]
\centering\small
\begin{tabular}{ll}
\toprule
Role & Configured endpoint \\
\midrule
Agent & \code{openai/openai/gpt-6.2-sol} \\
Agent & \code{openai/openai/gpt-6-luna} \\
Agent & \code{gcp/google/gemini-3.8-flash} \\
Agent & \code{nvidia/zai-org/glm-5.3} \\
Agent & \code{nvidia/moonshotai/kimi-k3.1-pro} \\
Agent & \code{nvidia/deepseek-ai/deepseek-v4.1-flash-1017} \\
Agent & \code{nvidia/qwen/qwen3.8-27b} \\
Simulated user & \code{gcp/google/gemini-4-argon} \\
Perception classifier & TypeSafe \code{jev-latest} \\
Controlled text judge & \code{azure/openai/gpt-6.1-sol} \\
\bottomrule
\end{tabular}
\caption{Endpoint identities recorded by the benchmark configuration and controlled evaluation.}
\end{table*}

Table~\ref{tab:model-breakdown} reports each model's lexical evidence profile separately by domain. All percentages use that row's lexical occurrences as denominator. Counts combine the four lexical construction families and terms for source attribution, with their per-family distinction retained in Table~\ref{tab:grounding}. The rows have 20 conversations each, except Kimi in telecommunications, which has 19.

\begin{table*}[t]
\centering\small
\setlength{\tabcolsep}{5pt}
\begin{tabular}{llrrrrrr}
\toprule
Domain & Model & Occurrences & Background & +Situation & +User & +Explanation & Total grounded \\
\midrule
Medicine & DeepSeek-v4.1-flash & 3,225 & 12.3 & 8.3 & 0.7 & 19.1 & 40.4 \\
Medicine & Gemini-3.8-flash & 2,362 & 16.5 & 8.0 & 0.3 & 22.4 & 47.1 \\
Medicine & GLM-5.3 & 2,494 & 13.9 & 7.4 & 1.0 & 24.4 & 46.8 \\
Medicine & GPT-6-luna & 1,061 & 10.5 & 12.0 & 0.7 & 19.3 & 42.4 \\
Medicine & GPT-6.2-sol & 1,235 & 12.7 & 7.9 & 1.6 & 19.0 & 41.2 \\
Medicine & Kimi-K3.1-pro & 2,365 & 15.0 & 9.6 & 0.4 & 17.3 & 42.3 \\
Medicine & Qwen3.8-27B & 3,474 & 11.5 & 6.8 & 1.2 & 24.8 & 44.3 \\
Coding & DeepSeek-v4.1-flash & 4,106 & 39.7 & 17.5 & 2.1 & 4.1 & 63.3 \\
Coding & Gemini-3.8-flash & 3,440 & 42.9 & 27.6 & 1.6 & 2.5 & 74.6 \\
Coding & GLM-5.3 & 5,128 & 38.9 & 18.0 & 1.5 & 6.9 & 65.2 \\
Coding & GPT-6-luna & 1,897 & 35.4 & 29.8 & 3.4 & 4.6 & 73.3 \\
Coding & GPT-6.2-sol & 1,959 & 34.8 & 23.6 & 2.4 & 3.6 & 64.4 \\
Coding & Kimi-K3.1-pro & 3,076 & 34.9 & 22.7 & 2.3 & 3.2 & 63.0 \\
Coding & Qwen3.8-27B & 3,987 & 36.1 & 22.3 & 2.2 & 4.3 & 65.0 \\
Telecom & DeepSeek-v4.1-flash & 422 & 43.6 & 15.2 & 2.4 & 4.7 & 65.9 \\
Telecom & Gemini-3.8-flash & 354 & 46.3 & 10.5 & 2.5 & 5.1 & 64.4 \\
Telecom & GLM-5.3 & 332 & 47.3 & 13.3 & 0.6 & 5.1 & 66.3 \\
Telecom & GPT-6-luna & 251 & 42.6 & 12.4 & 0.4 & 0.0 & 55.4 \\
Telecom & GPT-6.2-sol & 340 & 47.4 & 12.1 & 0.6 & 4.1 & 64.1 \\
Telecom & Kimi-K3.1-pro & 313 & 53.0 & 10.5 & 2.6 & 1.9 & 68.1 \\
Telecom & Qwen3.8-27B & 691 & 44.3 & 12.4 & 1.3 & 7.8 & 65.8 \\

\bottomrule
\end{tabular}
\caption{Lexical evidence profiles by model and domain. Evidence columns are sequential percentage-point increments; the last column is the complete grounded percentage.}
\label{tab:model-breakdown}
\end{table*}

\section{Reproduction}

The project contains the Lean library and executables under \code{lean/formal}, collection and analysis scripts under \code{lean/py}, benchmark settings under \code{lean/benchmark}, and the saved conversation and measurement records. From the project root, the following commands rebuild the formal programs and the cumulative context report:
\begin{quote}\small\ttfamily
cd lean/formal\\
lake build\\
lake env lean Audit.lean\\
cd ../..\\
python3 lean/py/context\_ablation.py
\end{quote}
The replay uses existing records and makes no classifier or generation calls. It checks full-stage equality with the saved judgments, full scoring equality, monotonicity across cumulative stages, and certification of every grounded lexical use. Regenerating the collection additionally requires access to the configured model services, source environments, parser, and classifier. Input records and executables are identified in the replay's existing manifest.

\section{Supplementary Context Semantics}
\label{app:context}

Context can establish the intended sense of a lexical construction. We attach this information to four lexical families and to an additional technical-term family. A noun stack has a relation concept; a converted verb has an intended-sense concept. This module asks whether evidence for that concept is available at the use. It supplies a second annotation on an occurrence already recorded by the feature layer.

Let $\mathcal C$ be a finite set of concept identifiers. A reader configuration contains established concepts $K$, possibly known concepts $K^{?}$, composition rules $C$, and a completeness flag $w$. A rule $h\leftarrow D$ makes its head available once all concepts in its finite dependency set $D$ are available. An explanation in familiar language can have an empty dependency set; an explanation using further technical concepts retains those dependencies.

Ordered events record a use, a naming introduction, or an explanation:
\begin{align}
e_t\in\{&\operatorname{use}(i,c,q),\operatorname{intro}(c),\nonumber\\
       &\operatorname{explain}(h,D,v,s)\}.
\end{align}
Here $i$ identifies the occurrence, $q$ marks certainty of its sense assignment, $v$ is explanation validity (yes, no, or unsure), and $s$ is an optional scope endpoint. Events occur where their spans complete. At use $t$, preceding explanations still in scope form certain rules $R_t^+$ and possible rules $R_t^{?}$; both include $C$, and the possible set additionally includes unsure explanations.

For rules $R$, let $H_R(X)$ contain the heads whose dependencies all belong to $X$. For initial concepts $A$, least closure computes finite derivability:
\begin{equation}
\Cl_R(A)=\mu X.\bigl(A\cup H_R(X)\bigr).
\label{eq:closure}
\end{equation}
The certain and possible sets are $G_t^+=\Cl_{R_t^+}(K)$ and $G_t^{?}=\Cl_{R_t^{?}}(K\cup K^{?})$. For concept $c$, the status is
\begin{equation}
\operatorname{status}_t(c)=
\begin{cases}
\ok & q\land c\in G_t^{+},\\
\viol & w\land q\land c\notin G_t^{?},\\
\unk & \text{otherwise}.
\end{cases}
\label{eq:status}
\end{equation}
Thus the context judgment depends on available knowledge, valid explanations, and their temporal order. A rule $b\leftarrow\{a\}$ can establish $b$ from known $a$. A cycle $b\leftarrow\{c\}$, $c\leftarrow\{b\}$ needs an external basis. These properties make the context annotation inspectable while leaving the six-family construction profile intact.

\section{Supplementary Context Protocol}
\label{app:context-protocol}
\paragraph{Evidence sources.}
Background knowledge comes from the reader lexicon and familiarity estimates. Situational knowledge comes from lexical matches in the user's private case information. User-established expressions come from earlier user messages, using lexical matches for rare combinations and noun stacks and a same-sense check for figurative uses. Technical-term mentions and requests for their meaning supply no such rule. Prior explanations are identified in earlier assistant sentences and encoded as explanation events before the affected use. The saved natural-dialogue rules have empty dependency lists. The controlled suite also instantiates rules with nonempty dependencies.

\subsection{Cumulative Evidence Replay}

We hold the saved feature occurrences, concept keys, classifier probabilities, and policy fixed. Five stages expose progressively more recorded evidence: no lexical context; background knowledge; background plus situation; those sources plus user-established expressions; and all sources plus prior explanations. At each stage, Lean recomputes every lexical status and dialogue metric. A stage's additional grounding is the increase in $\ok$ occurrences over the preceding stage.

The historical collector queries evidence sources in priority order and retains a sufficient source once found. The replay follows those saved facts in the same order. Background and situational facts populate the reader configuration, while user and assistant evidence populate ordered explanation events. We also run the full evidence stage with the completeness flag switched to open world. The complete replay is checked against every saved occurrence verdict and full scoring output.

\subsection{Multi-turn Metrics}

For each conversation, the first use of each term key defines one new concept introduction. We record whether that use has a basis and count subsequent grounded occurrences as grounded reuse. Let $s$ be the first user turn with confusion probability at least 0.70, starting from turn~2. Let $F$ contain first term uses, with turn $t(u)$ and status $v(u)$. Drift is
\begin{equation}
D_s=\sum_{\substack{u\in F\\t(u)\geq s}}\mathbf{1}[v(u)=\viol].
\end{equation}
The signal turn is included because its user message precedes the agent reply. We report the number of signal-bearing conversations and the mean drift over those conversations. This preserves the distinction between an absent signal and a measured drift of zero.

\section{Supplementary Context Results}
\label{app:context-results}
\begin{table}[t]
\centering\small
\begin{tabular}{lrrrrr}
\toprule
Group & $n$ & Lean & No ctx. & Def. & LLM \\
\midrule
Terms & 100 & 100 & 50 & 60 & 85 \\
Noun stacks & 125 & 100 & 84 & 88 & 70 \\
Figurative & 50 & 100 & 30 & 80 & 74 \\
Denominal & 25 & 100 & 60 & 60 & 64 \\

\bottomrule
\end{tabular}
\caption{Test agreement with controlled specification labels (\%). No ctx. removes reader and explanation context. Def. checks prior definition presence. The LLM judge receives preceding text, the complete target sentence, and the reader profile.}
\label{tab:controlled}
\end{table}

\subsection{Lexical Evidence}

The context module asks which lexical occurrences have an available derivation for their intended sense or relation. Table~\ref{tab:grounding} reports the result by family. Across the four lexical construction families, 3,033 of 8,712 occurrences have recorded support, a grounded share of 34.8\%. The remaining 5,679 lack a derivation under the full recorded evidence. Technical terms have a separate grounded share of 63.6\%, or 21,491 of 33,800 occurrences.

\begin{table}[t]
\centering\small
\begin{tabular}{lrrr}
\toprule
Family & Occur. & Grounded & \% \\
\midrule
Rare combinations & 4,977 & 2,111 & 42.4 \\
Noun stacks & 1,492 & 602 & 40.3 \\
Denominal verbs & 1,214 & 180 & 14.8 \\
Inanimate subjects & 1,029 & 140 & 13.6 \\
\midrule
Technical terms & 33,800 & 21,491 & 63.6 \\

\bottomrule
\end{tabular}
\caption{Full-evidence lexical grounding by family. The first four rows correspond to the lexical construction families; technical terms are an additional family.}
\label{tab:grounding}
\end{table}

\paragraph{Recorded sources differ by domain.}
Table~\ref{tab:stages} adds evidence in the saved source order. Background knowledge grounds 12,368 lexical occurrences; situation adds 6,867, earlier user usage adds 657, and prior explanations add 4,632. These totals combine terms and lexical constructions for source attribution.

\begin{table*}[t]
\centering\small
\begin{tabular}{lrrrrrr}
\toprule
Domain & Occurrences & Background & +Situation & +User & +Explanation & Remaining \\
\midrule
All & 42,512 & 12,368 (29.1) & 6,867 (16.2) & 657 (1.5) & 4,632 (10.9) & 17,988 \\
Medicine & 16,216 & 2,156 (13.3) & 1,327 (8.2) & 131 (0.8) & 3,466 (21.4) & 9,136 \\
Coding & 23,593 & 8,967 (38.0) & 5,204 (22.1) & 485 (2.1) & 1,037 (4.4) & 7,900 \\
Telecom & 2,703 & 1,245 (46.1) & 336 (12.4) & 41 (1.5) & 129 (4.8) & 952 \\

\bottomrule
\end{tabular}
\caption{Sequential attribution of recorded lexical grounding. Each evidence column gives additional grounded occurrences and their percentage of the fixed row total. Remaining counts use the complete closed-world replay. Terms and construction families contribute to this source-attribution table.}
\label{tab:stages}
\end{table*}

\begin{table*}[t]
\centering\small
\setlength{\tabcolsep}{4pt}
\begin{tabular}{lrrrr}
\toprule
Domain & First V/$n$ & Reuse & Signal & Drift \\
\midrule
Medicine & 4,355/5,511 & 5,146 & 140/140 & 19.51 \\
Coding & 1,953/5,911 & 9,612 & 139/140 & 10.21 \\
Telecom & 402/949 & 1,072 & 34/139 & 2.65 \\

\bottomrule
\end{tabular}
\caption{Term dynamics. First V/$n$ counts ungrounded first uses over all first term uses. Reuse counts subsequent grounded occurrences. Signal gives signal-bearing dialogues over all dialogues. Drift is the mean number of new ungrounded concepts over signal-bearing dialogues.}
\label{tab:temporal}
\end{table*}

Medicine receives 21.4 percentage points of additional support from prior explanations. In coding, background and situation together ground 60.1\% of lexical occurrences, with another 4.4 points from explanations. These allocations reflect the specified readers and saved evidence: a lay patient and a developer familiar with a library's public API begin with different bases. Appendix~\ref{app:models} gives the model-level decomposition.

\paragraph{Context changes can be traced to an event.}
In one medical conversation, the user introduces ``sleepover test'' at turn~6. The agent subsequently writes, ``You do NOT have to wait for the hospital sleepover test.'' Adding the saved user evidence grounds the rare combination ``sleepover test''; the longer noun stack has its own relation key and path. Both constructions remain counted, and each context change has an identifiable evidence source.

\subsection{Supplementary Multi-turn Analysis}

Table~\ref{tab:temporal} reports term first uses and subsequent reuse. Under the full evidence replay, 4,355 of 5,511 first term uses in medicine lack a derivation, compared with 1,953 of 5,911 in coding and 402 of 949 in telecommunications. Grounded reuse totals 5,146, 9,612, and 1,072 subsequent occurrences, respectively.

Signal-bearing conversations introduce a mean of 19.51 new ungrounded term concepts after the first confusion signal in medicine, 10.21 in coding, and 2.65 in telecommunications. Signals occur in 140/140, 139/140, and 34/139 conversations, respectively. These annotations identify where new concepts enter the dialogue after a request for clarification, alongside the construction profiles of the replies.

\end{document}